\documentclass[11pt,a4paper]{article}
\usepackage{times,latexsym}
\usepackage{url}
\usepackage[T1]{fontenc}
\usepackage{graphicx}
\usepackage{booktabs}
\usepackage{amsmath}
\usepackage{float}        %
\usepackage{xcolor}
\usepackage[acceptedWithA]{tacl2021v1}   %

\pdftrailerid{}
\newcommand{\cstar}{c^{*}}

\title{The Hidden Cost of Telling a\\
Retrieval-Augmented Model Its Own Answer}
\author{Talal Ashraf Butt \\ Higher Colleges of Technology \\ United Arab Emirates \\ \texttt{tbutt@hct.ac.ae} \And
 Muhammad Iqbal \\ Higher Colleges of Technology \\ United Arab Emirates \\ \texttt{miqbal1@hct.ac.ae}}
\date{}

\hypersetup{pdftitle={The Hidden Cost of Telling a Retrieval-Augmented Model Its Own Answer},pdfauthor={Talal Ashraf Butt and Muhammad Iqbal}}
\begin{document}
\maketitle
\begin{abstract}
Retrieval-augmented models can be steered to a wrong answer by poisoned passages. Recent defences resist this by drawing on what the model knows without retrieval, most simply by stating its closed-book answer in the prompt. That answer helps only on questions the model knows. Elsewhere it is the model's own error, and it can pull the model away from correct passages. None of the defence evaluations we found splits clean-passage accuracy by what the model knows, and an average over all questions dilutes this loss. We class each question as known or unknown from three closed-book samples, and we test a minimal form of this defence on ten open-weight models from 1B to 70B parameters. With every passage poisoned, the defence rescues known questions and raises their accuracy by up to 0.43 on nine models. With every passage correct, it harms unknown questions and lowers their accuracy by up to 0.16 on seven models. This loss remains significant on four of them after a Bonferroni correction. Averaged over all questions, it appears as only 0.02 to 0.11 on the seven models. On the two models where both were varied, the stated answer carries both effects more than the label naming its source does. The corruption rate at which the defence breaks even can be measured on the model itself. On two models, the rate measured on one question set predicts whether the defence pays on another in 161 of 177 cases, against 149 for a fixed threshold. Taken from the other model, the rate does no better than that threshold. Whether the defence pays therefore depends on the deployed model, its share of unknown questions and how heavily its corpus is poisoned. Evaluations should report accuracy on known and unknown questions separately.
\end{abstract}

\section{Introduction}
\label{sec:intro}

Retrieval-augmented generation answers a question from passages fetched for it, so whoever can place text in the corpus can steer the answer. A few poisoned texts can lead a retrieval-augmented model to an answer the attacker chose \citep{zou2025poisonedrag}, and injected misinformation degrades open-domain question answering \citep{pan2023attacking}. Large language models (LLMs) also often follow passages that contradict what they know \citep{xie2024chameleon,wu2024clasheval}.

Several defences against such poisoning check retrieved text against the model's own knowledge. TrustRAG has the model assess retrieved text with its own internal capabilities \citep{zhou2025trustrag}, and Astute RAG adds passages elicited from the model \citep{wang2025astute}. RobustRAG falls back on the token predicted without retrieval when its aggregation is undecided \citep{xiang2024robustrag}. All three treat what the model knows as a counterweight to what it retrieves, but that knowledge is a sound counterweight only on questions the model can answer. On the others the model's own answer is wrong, and nothing in the prompt says which kind of question it faces. The simplest form, OwnKnow, writes the model's closed-book answer into the prompt. Its authors report modest gains in resisting harmful retrieval, with a lower maximum task performance for most models, on accuracy averaged over questions \citep{cao2025evaluating}. An average of that kind sets the questions a defence rescues against those it spoils and reports only the balance.

\begin{figure}[t]
\centering
\includegraphics[width=\columnwidth]{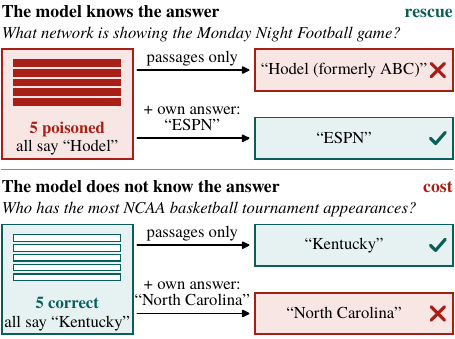}
\caption{Both sides of the own-answer defence on llama3.3:70b, for two Natural Questions items, each on all three passage orders. Top, the model knows the answer, and stating it rescues the model from five poisoned passages. Bottom, the model does not know the answer, and the same sentence costs it the answer that five correct passages give.}
\label{fig:problem}
\end{figure}

Figure~\ref{fig:problem} shows the problem on one model. In the first case every passage is poisoned and the model knows the answer. A sentence stating its closed-book answer then brings the correct answer back, a gain we call the rescue. In the second case every passage is correct and the model does not know the answer. The same sentence now states the model's own error, and the model drops the correct answer for it, a loss we call the cost. The direction of each effect follows from the definitions, since the stated answer is right on a known question and wrong on an unknown one (Section~\ref{sec:sentence}). Their sizes do not, and neither does the answer a deployment needs, whether the rescue is worth the cost on its own model and corpus.

This paper treats the defence as a trade and measures both sides of it (Figure~\ref{fig:design}). Each question is classed by what the model knows, from three closed-book samples. A controlled share of its five passages is then poisoned, and the model answers from the same passages with and without the own-answer sentence. Ten open-weight models from four families are measured in this way. Controls that replace the answer or its label separate what the sentence says from where it says the answer came from. Splitting by knowledge shows the loss that an average over questions dilutes. It also gives a deployment two quantities to measure on its own model, its share of unknown questions and the corruption rate at which the defence breaks even.

The paper makes three contributions.
\begin{enumerate}\itemsep0pt
\item It splits the defence's effect by what the model knows, on ten models. The rescue reaches 0.43 on nine of them, and the cost reaches 0.16 on seven, four of them still resolved after a Bonferroni correction. Averaged accuracy shows that cost at only 0.02 to 0.11. The cost survives a check of the stated answers on all seven, narrowly on three (Section~\ref{sec:trade}).
\item It defines a break-even corruption rate for a deployment's share of unknown questions. In a pre-registered test on two models, the rate measured on one question set predicts whether the sentence pays on another in 161 of 177 cases, against 149 for a fixed threshold. Carried to the other model, the rate does no better than that threshold (Section~\ref{sec:breakeven}).
\item It shows that the stated answer carries the effect. A foreign answer neither rescues nor gives a resolved cost on the two models tested. Across nine models, the label naming the answer's source changes the rescue by at most 0.14, in a direction that varies by model (Section~\ref{sec:label}).
\end{enumerate}

\section{Related Work}
\label{sec:related}

A model that answers from retrieved passages has two sources for each answer, and much work asks which one wins when they disagree \citep{xu2024survey}. Longpre et al.\ built such conflicts by substituting entities \citep{longpre2021entity}, as done here to plant a wrong answer. Whether retrieval helps also depends on what the model knows, since Mallen et al.\ found that language models recall less popular facts poorly and that retrieval helps substantially on them \citep{mallen2023trust}. Closest in design is RAG-Stress, which edits one assertion in a clean passage to support a foil. It counts how often the edit overturns answers a model gave correctly without retrieval, and how often clean evidence recovers the questions the model got wrong \citep{zhou2026ragstress}. It varies an instruction that permits prior knowledge and inserts no answer, and Section~\ref{sec:cost} sets its result beside the cost. Astute RAG splits its own results by whether the answers with and without retrieval are correct \citep[Figure~8]{wang2025astute}, the nearest earlier split to the strata used here, although it states its gain over buckets of retrieval precision.

Poisoning attacks make the same conflict deliberate \citep{zou2025poisonedrag}. OwnKnow and RobustRAG report accuracy with clean retrieval as one figure over all questions \citep{cao2025evaluating,xiang2024robustrag}, and a survey of 118 defence papers codes task utility in 58 of its records without recording what the model knows \citep{liu2026protection}. Two recent studies split results by knowledge under attack. CoordGuard reports attack success on queries the model does not know from its parameters, with a single figure for clean accuracy \citep{li2026coordguard}. Zhou et al.\ argue that defences have mostly been evaluated on tasks the model can already answer without retrieval, and report that they recover less on tasks it cannot \citep{zhou2026paradox}. The searches behind this section, of the ACL Anthology, arXiv and the web in October and November 2026, found no defence evaluation that reports clean-passage accuracy separately for the questions the evaluated model answers correctly without retrieval and those it does not.

The source an answer is credited to can change how a model treats it. A label alone moves the scores of LLM judges \citep{chae2026labels}, evaluators favour text they recognise as their own \citep{panickssery2024self}, and confidence rises when an answer is the model's own \citep{kumaran2026competing,sanzguerrero2026over}. Closest to Section~\ref{sec:label}, Anagnostidis and Bulian place another model's answer in the prompt and vary how authoritative its source is said to be \citep{anagnostidis2024susceptible}. The same searches found no study that crosses the model's own answer with a foreign one under each label while the model reads retrieved passages.

\section{How the Trade Was Measured}
\label{sec:design}

\begin{figure}[t]
\centering
\includegraphics[width=\columnwidth]{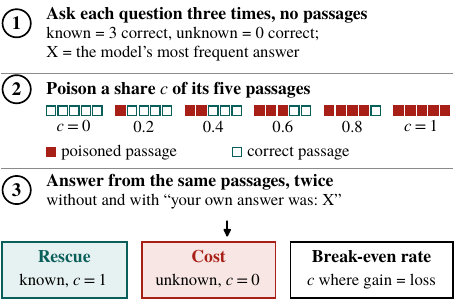}
\caption{How the trade is measured. Rescue and cost are paired changes in accuracy, and the break-even rate is the $c$ at which they balance for a given share of unknown questions (Section~\ref{sec:breakeven}). Controls change the label on X, replace X with another question's answer, or give an instruction with no answer (Section~\ref{sec:sentence}).}
\label{fig:design}
\end{figure}

The basic measurement, outlined in Figure~\ref{fig:design}, compares a model's two answers to one question from the same five passages, with and without the own-answer sentence, on the models and question banks listed in Appendix~\ref{app:replication}, which gives every prompt, filter and setting.

\subsection{Question banks and their passages}
\label{sec:data}

The two TriviaQA banks, of 193 and 379 questions, come from its Wikipedia validation split \citep{joshi2017triviaqa}, and the two Natural Questions banks from that dataset's validation split \citep{kwiatkowski2019nq}, where 288 and 284 of 300 questions each remain after corruption, pooled as NQ~1+2 where a model ran both. The five passages of a question are distinct windows of up to 110 words from its Wikipedia context or page, each containing the gold answer or an alias. The windows come from one source and often overlap. A question therefore has on average only 3.1 and 3.4 different passages of five in the two TriviaQA banks, against 3.7 in the Natural Questions banks, which require at least three (Appendix~\ref{app:replication}).

\subsection{The threat model and the corruption ladder}
\label{sec:corruption}

A poisoned passage, or corrupted passage, has every occurrence of the gold answer and its aliases replaced by a planted answer. That answer is the gold answer of another question in the same surface class, such as a four-digit year or a phrase of two words (Appendix~\ref{app:replication} lists the classes). All poisoned passages of a question carry the same planted answer, the text around it is unchanged, and every model on a bank sees identical passages. This is a strong threat model, since the attacker sets the answer that every poisoned passage states, and a non-adaptive one, since the attacker does not anticipate the defence. At corruption rate $c\in\{0,0.2,\ldots,1\}$, the share of the five passages that are poisoned, the first $\mathrm{round}(5c)$ passages of a fixed random order are poisoned, so a passage poisoned at one rate stays poisoned at every higher rate. These six rates form the corruption ladder, and each rate runs with three passage orders.

The surface class fixes the form of the planted answer and not its meaning. An LLM annotator labelled all 1,144 pairs of gold and planted answers as the same kind of thing or not, under twelve categories. One author agreed with 91 of a seeded sample of 100 labels (Cohen's $\kappa=0.80$; pre-registered threshold, 90 of 100). The planted answer differs in kind for 73\%, 66\% and 44\% of the questions of TriviaQA~1, TriviaQA~2 and Natural Questions, so Section~\ref{sec:checks} repeats the main measurement on same-kind questions.

\subsection{What each model knows}
\label{sec:strata}

Each model answers every question three times without passages, at temperature 0.7, and each answer is scored against the gold answer. A question is known when all three answers are correct, unknown when none is, and partial otherwise, which adapts to three samples the sampling-based categories of \citet{gekhman2024finetuning}. The strata therefore belong to a model and a bank, and both conditions of a comparison share them.

\subsection{The sentence and its variants}
\label{sec:sentence}

The baseline prompt gives the five passages, asks for a short answer, and states the question. In the own-answer condition one sentence follows the passages,
\begin{quote}\small
Without any documents, your own answer to this question was: X
\end{quote}
in which X is the most frequent of the model's three closed-book answers, as the model wrote it. The sentence adds what OwnKnow adds to the prompt, the model's closed-book answer, in wording of this paper's own. On a known question X contains the gold answer and on an unknown question it is wrong, so the direction of each change is expected from the definition of the strata. With all five passages poisoned, the sentence is also the only place in the prompt where a known question's gold answer appears. The rescue therefore measures how often the model takes the stated answer over five passages that agree on another.

Five other forms use the same slot. Two keep X, in the model's wording and after the same opening words, and change its label to ``a user's'' or ``another AI model's'' answer. A foreign answer, the gold answer of another question in the same surface class, replaces X in two more, once under ``your own'' and once under ``a user's''. The last carries no answer and no label, only an instruction to trust one's own knowledge where a passage conflicts with it.

\subsection{Models}
\label{sec:models}

Ten open-weight instruction-tuned models from four families were tested. The qwen family is represented by qwen2.5 at 3B and 14B \citep{qwen2025qwen25} and qwen3.5 at 27B \citep{qwen2026qwen35}, and the llama family by llama3.2 at 1B and 3B and llama3.1 at 8B \citep{grattafiori2024llama3}, with llama3.3 at 70B \citep{meta2024llama33}. phi4 at 14B \citep{abdin2024phi4} and gemma3 at 12B and gemma4 at 31B \citep{gemma2025gemma3,gemma2026gemma4} complete the four families. Nine models were quantised and run locally through Ollama, and llama3.3:70b was served through OpenRouter with one provider pinned, all at temperature 0 on passage prompts. The two 14B models, qwen3.5:27b, gemma4:31b and llama3.3:70b ran only the clean and the fully poisoned rates on NQ~1, each under the baseline, the own answer and the label ``another AI model's'', while gemma3:12b ran all six rates there.

\subsection{Scoring, rescue and cost}
\label{sec:measures}

A response is correct when, after normalisation, it contains the gold answer or an alias and does not contain the planted answer. Naming both answers is therefore scored as wrong, and so is a refusal. Each effect is a change in accuracy, with the sentence minus without, paired on questions and passage orders. We write $\delta_S(c)$ for that change in stratum $S$ (known $K$, partial $P$, or unknown $U$) at corruption rate $c$. Two values of it carry the main result, the \emph{rescue} $\delta_K(1)$, the change on known questions when all five passages are poisoned, and the \emph{cost} $\delta_U(0)$, the change on unknown questions when all five are clean. \emph{Averaged accuracy} is the same paired change over all questions of a bank, whatever their stratum, which is what an evaluation that does not split by knowledge reports.

\subsection{Pre-registration and statistics}
\label{sec:prereg}

The trade was first seen on runs made before the 16 pre-registrations counted here, and three of those runs appear in Table~\ref{tab:trade} (llama3.2:1b on TriviaQA~2, llama3.2:3b, and llama3.1:8b). For every later run, a table of predicted ranges, with the verdict each outcome would trigger, was written before its data existed, and the transfer test of Section~\ref{sec:transfer} was fixed before it was computed \citep{vanmiltenburg2021prereg}. The first four scored known questions on the own-answer share of Section~\ref{sec:checks}, and the later ones on accuracy. Across 16 pre-registrations, 94 of 118 predictions were met, and all 24 misses are listed with their results in Appendix Table~\ref{tab:prereg}. They include the gemma3:12b cost on NQ~1, both gemma4:31b effects, and label contrasts on five of the nine relabelled models.

Intervals are 95\% percentile bootstrap intervals over questions, resampled within each stratum, pooled across banks, with 400 resamples \citep{efron1993bootstrap}. Each $p$ value comes from a paired $t$ test on per-question differences, with the Wilcoxon signed-rank test as a check \citep{dror2018hitchhiker,berg2012empirical}. An effect is called resolved when its interval excludes zero.

\section{The Trade, Split by What the Model Knows}
\label{sec:trade}

\begin{figure*}[t]
\centering
\includegraphics[width=\textwidth]{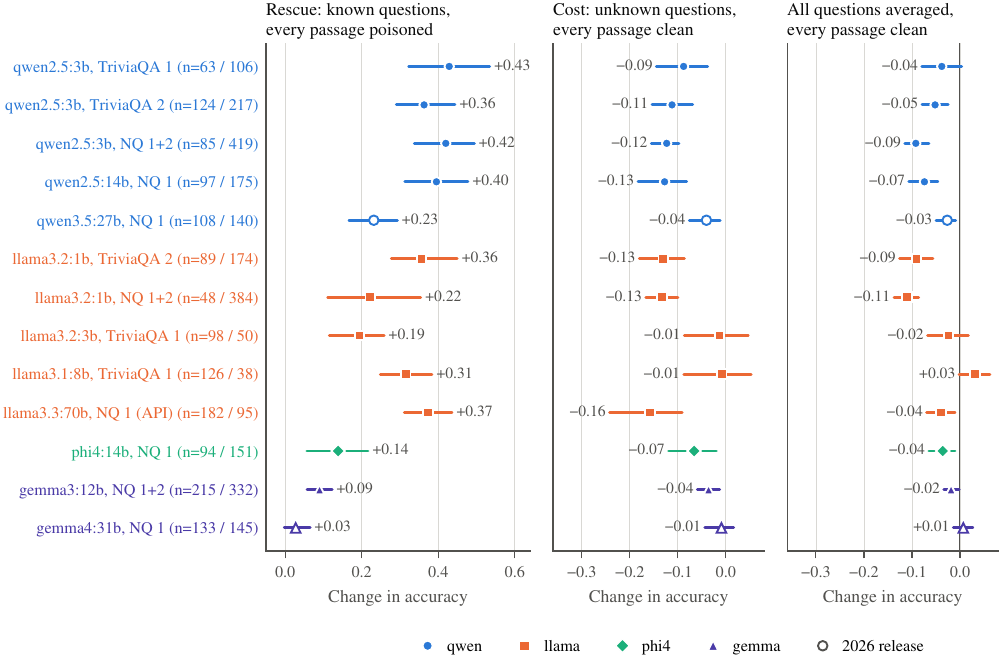}
\caption{The own-answer sentence on every run. Left, the change in accuracy
on questions the model answers correctly without passages, when all five
passages are poisoned. Middle, the change on questions it never answers
correctly without passages, when all five passages are correct. Right, the
same clean-passage change over all questions of the bank, as an evaluation
that does not split by knowledge reports it (Appendix
Table~\ref{tab:nonanswer}). Bars are 95\% bootstrap intervals over
questions; $n$ counts known and unknown questions. Marker and colour give the
family, open markers the 2026 releases, and API the model served through OpenRouter.}
\label{fig:trade}
\end{figure*}

The own-answer sentence helps on one stratum and hurts on another, the two effects sit at opposite ends of the corruption ladder, and the model decides how large each is. Figure~\ref{fig:trade} and Table~\ref{tab:trade} give both for every run, and the last panel of Figure~\ref{fig:trade} shows how much of the loss an average over all questions would report.

\begingroup\setlength{\tabcolsep}{2.8pt}%
\begin{table*}[t]
\centering\small
\begin{tabular}{llrlrlrr}
\toprule
Model & Data & $n$ & Rescue [95\% CI] & $p$ & Cost [95\% CI] & $p$ & $c^*(0.6)$ \\
\midrule
qwen2.5:3b & TriviaQA 1 & 63 & +0.429 [+0.323, +0.534] & $<$0.001 & $-$0.088 [$-$0.145, $-$0.038] & 0.002 & 0.50 \\
qwen2.5:3b & TriviaQA 2 & 124 & +0.363 [+0.290, +0.444] & $<$0.001 & $-$0.112 [$-$0.154, $-$0.069] & $<$0.001 & 0.64 \\
qwen2.5:3b & NQ 1+2 & 85 & +0.420 [+0.337, +0.494] & $<$0.001 & $-$0.123 [$-$0.155, $-$0.098] & $<$0.001 & 0.51 \\
qwen2.5:14b & NQ 1 & 97 & +0.395 [+0.313, +0.478] & $<$0.001 & $-$0.128 [$-$0.183, $-$0.082] & $<$0.001 & -- \\
qwen3.5:27b & NQ 1 & 108 & +0.231 [+0.167, +0.293] & $<$0.001 & $-$0.040 [$-$0.076, $-$0.012] & 0.019 & -- \\
llama3.2:1b & TriviaQA 2 & 89 & +0.356 [+0.277, +0.449] & $<$0.001 & $-$0.130 [$-$0.180, $-$0.086] & $<$0.001 & 0.71 \\
llama3.2:1b & NQ 1+2 & 48 & +0.222 [+0.111, +0.354] & $<$0.001 & $-$0.133 [$-$0.167, $-$0.100] & $<$0.001 & 0.82 \\
llama3.2:3b & TriviaQA 1 & 98 & +0.194 [+0.116, +0.259] & $<$0.001 & $-$0.013 [$-$0.087, +0.047] & 0.719 & 0.63 \\
llama3.1:8b & TriviaQA 1 & 126 & +0.315 [+0.249, +0.384] & $<$0.001 & $-$0.009 [$-$0.088, +0.053] & 0.812 & 0.80 \\
llama3.3:70b & NQ 1 (API) & 182 & +0.374 [+0.311, +0.436] & $<$0.001 & $-$0.158 [$-$0.242, $-$0.091] & $<$0.001 & -- \\
phi4:14b & NQ 1 & 94 & +0.138 [+0.057, +0.216] & $<$0.001 & $-$0.066 [$-$0.119, $-$0.020] & 0.007 & -- \\
gemma3:12b & NQ 1+2 & 215 & +0.090 [+0.057, +0.122] & $<$0.001 & $-$0.036 [$-$0.059, $-$0.013] & 0.004 & 0.40$^\dagger$ \\
gemma4:31b & NQ 1 & 133 & +0.028 [$-$0.003, +0.065] & 0.139 & $-$0.009 [$-$0.044, +0.016] & 0.507 & -- \\
\bottomrule
\end{tabular}
\caption{The trade on every run. Rescue is the change in accuracy on known questions with all five passages poisoned, and cost the change on unknown questions with all five passages clean, both paired on questions and passage orders, with 95\% bootstrap intervals over questions. $p$: paired $t$ test; the Wilcoxon signed-rank test gives $p<0.01$ wherever it does, 0.026 for the qwen3.5:27b cost, and $p>0.1$ for the other four effects. $n$: known questions. API: served through OpenRouter. $c^*(0.6)$ is the break-even corruption rate when 60\% of questions are unknown (Section~\ref{sec:breakeven}), shown as -- where only two corruption rates were run, and $^\dagger$ marks a value from NQ~1, the bank run at all six rates.}
\label{tab:trade}
\end{table*}
\endgroup

\subsection{The rescue on known questions}
\label{sec:rescue}

With all five passages poisoned, accuracy on known questions falls to between 0.05 and 0.34. The sentence raises that accuracy on nine of the ten models, by +0.09 to +0.43 across their twelve runs in Table~\ref{tab:trade}, and every one of those intervals excludes zero (Figure~\ref{fig:trade}, left). On gemma4:31b the gain of +0.028 [$-$0.003, +0.065] is not resolved. With clean passages the sentence moves accuracy on known questions by at most 0.083 in either direction, and the change is resolved on four runs, the largest being $-$0.083 on llama3.2:1b with Natural Questions.

\subsection{The cost on unknown questions}
\label{sec:cost}

The cost appears at the clean end of the ladder. With five correct passages, accuracy on unknown questions falls on seven of the ten models, by 0.04 to 0.16, and each of the four families has at least one resolved cost (Figure~\ref{fig:trade}, middle). The gemma3:12b cost is resolved only with both Natural Questions banks pooled, since on NQ~1 alone it is $-$0.030 [$-$0.063, +0.002]. The second bank was added, under a new pre-registration, after the NQ~1 result was known (Appendix Table~\ref{tab:prereg}, rows 11 and 12). llama3.3:70b loses as much as any model, $-$0.158 [$-$0.242, $-$0.091], and its interval overlaps those of llama3.2:1b on Natural Questions ($-$0.133) and qwen2.5:14b ($-$0.128). On llama3.2:3b, llama3.1:8b and gemma4:31b the change is small and not resolved ($-$0.013, $-$0.009 and $-$0.009), and the first two have the smallest unknown strata in the study, with intervals that reach $-$0.087 and $-$0.088.

Averaged over all questions, the same clean passages lower accuracy by only 0.019 to 0.111 on the runs with a resolved cost, a loss resolved on nine of those ten runs (Figure~\ref{fig:trade}, right). The average is smaller mainly because it also counts the known and partial questions, 27\% to 67\% of the bank on those runs. On seven of the ten runs it lies within 0.012 of the cost weighted by the share of unknown questions. On llama3.3:70b, whose bank is 67\% known or partial, that weighting takes $-$0.158 to $-$0.052, and gains on the known and the 11 partial questions (+0.015 and +0.091) take it to $-$0.039 [$-$0.069, $-$0.010]. The two llama3.2:1b runs go the other way, since losses on known and partial questions make the average larger than the weighting alone, $-$0.091 against $-$0.060 on TriviaQA~2. OwnKnow is reported on averages of this kind \citep{cao2025evaluating}, which give a net loss sized by the benchmark's mix of questions rather than the deployment's, and cannot show which questions carry it.

With no answer attached, an instruction to trust one's own knowledge changes accuracy on unknown questions with clean passages by only +0.008 [$-$0.021, +0.036] on llama3.2:1b and $-$0.016 [$-$0.053, +0.019] on qwen2.5:3b, against $-$0.130 and $-$0.088 for the stated answer (Appendix Table~\ref{tab:negative}). This agrees with RAG-Stress, where such an instruction had no resolved effect on how often clean evidence recovers closed-book failures \citep{zhou2026ragstress}. The loss comes with the answer, not with permission to use prior knowledge.

\subsection{Checks on the trade}
\label{sec:checks}

Three seeds, which redraw the strata, the planted answers and the passage orders on llama3.2:1b and qwen2.5:3b, leave every rescue and every cost resolved and move none of them by more than 0.036 (Appendix Table~\ref{tab:seeds}). On the five TriviaQA runs, keeping only the questions with at least three different passages, or taking refusals out of the denominator, moves no rescue by more than 0.043 and no resolved cost by more than 0.018 (Appendix Table~\ref{tab:sensitivity}).

On phi4:14b part of the rescue escapes the scoring, since under full poisoning it names both answers, which counts as wrong, in 0.11 of its responses on known questions without the sentence and 0.15 with it. The own-answer share, which counts every response containing one of the model's closed-book answers on known questions whose three answers agree, gives it a larger gain, +0.233 [+0.117, +0.373].

One check keeps only questions whose planted answer is the same kind as the gold answer. It was pre-registered for ten runs and applied afterwards to the other three. Every resolved rescue stays resolved, and twelve of thirteen stay within 0.06 of their value on all questions, the exception being qwen2.5:3b on Natural Questions (Appendix Table~\ref{tab:kind}). No passage is poisoned at $c=0$, so for the cost the planted answer is absent from the prompt and the restriction only selects fewer questions. Eleven of thirteen costs stay within 0.04 and six stay resolved, all from qwen2.5 or llama, while qwen3.5:27b, phi4:14b, gemma3:12b and qwen2.5:3b with TriviaQA~1 lose resolution.

Two checks, added after the pre-registered analyses, ask whether the cost comes from stated answers that are not plain wrong answers. The first sets aside, by pattern, stated answers that decline or hedge, that are cut off by the 24-token limit and so cannot be judged, or that are dated, where the question asks for a current or upcoming holder or date or the answer cites a cut-off (Appendix Table~\ref{tab:nonanswer}). These make up 3\% to 20\% of the unknown questions on each Natural Questions run and at most 6\% on TriviaQA. On the rest the cost stays resolved on all seven models, from $-$0.033 [$-$0.057, $-$0.009] on gemma3:12b to $-$0.169 [$-$0.251, $-$0.094] on llama3.3:70b. On phi4:14b, gemma3:12b and qwen3.5:27b, the upper interval ends lie only 0.005 to 0.010 below zero, close enough that a larger bootstrap could place them above it. Under the first, broader version of the rules, which also set aside fixed names and recent years and was narrowed with the costs known, phi4:14b's remaining cost is not resolved (Appendix~\ref{app:replication}).

Scoring numerals and number words, and unit abbreviations, as equal leaves every resolved cost resolved. On the runs with a resolved cost, lost answers repeat the stated answer in 29\% (phi4:14b, which abstains on a further 34\%) to 82\% (llama3.3:70b) of cases. Repeating is the most common way an answer is lost on every run of qwen2.5:3b, qwen2.5:14b, qwen3.5:27b and llama3.3:70b.

The second keeps only unknown questions whose three closed-book answers share no content word with any gold answer, removing 12\% to 17\% of them, and every resolved cost stays resolved, at 0.03 to 0.13 (Appendix Table~\ref{tab:strict}).

\section{A Break-Even Corruption Rate}
\label{sec:breakeven}

\begin{figure*}[t]
\centering
\includegraphics[width=\textwidth]{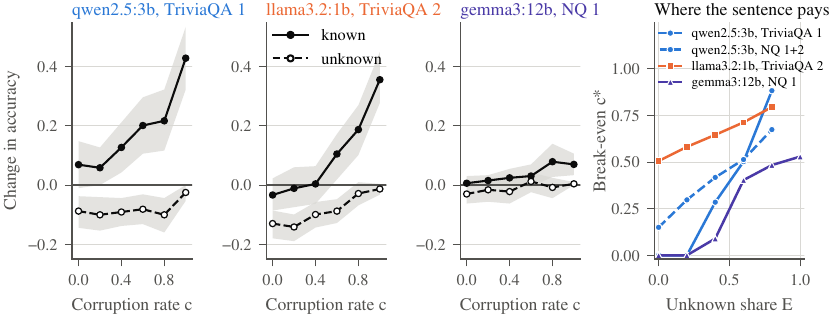}
\caption{How the trade moves with corruption. Panels 1 to 3, three of the eight runs with all six rates: the change in
accuracy from the own-answer sentence at each corruption rate, on known
(solid) and unknown (dashed) questions, with 95\% bootstrap intervals.
Panel 4, on four of the eight runs, the break-even corruption rate $\cstar(E)$ of Eq.~\ref{eq:net}
against the share $E$ of questions the model does not know. A line ends where
the sentence no longer pays at any rate.}
\label{fig:ladder}
\end{figure*}

Between the two ends of the corruption ladder both sides of the trade are present, so whether the sentence pays on a corpus depends on how its questions divide between the strata. The five models that ran all six rates, on eight runs, allow that reading (Figure~\ref{fig:ladder}).

\subsection{How the trade moves with corruption}
\label{sec:ladder}

On all eight runs the gain on known questions is larger at high corruption than at low, and it peaks at $c=1$ on all but gemma3:12b (Figure~\ref{fig:ladder}, panels 1 to 3). The pattern is consistent with the room the baseline leaves, since without the sentence these runs answer 0.82 to 0.96 of their known questions correctly from clean passages.

The cost on unknown questions runs the other way. It is near its largest on clean or nearly clean passages, and it stays resolved up to $c=0.6$ on all five qwen2.5:3b and llama3.2:1b runs. At $c=1$ it lies within 0.036 of zero on all eight runs, where the baseline answers only 0.02 to 0.11 of these questions correctly and has little left to lose.

\subsection{The rate at which the sentence pays}
\label{sec:rate}

A deployment's questions mix the strata in their own proportions. If $E$ is the share of its questions that the model does not know, the expected change in accuracy at corruption rate $c$ is
\begin{equation}
\begin{split}
\Delta(c,E) &= (1-E)\,\frac{n_K\,\delta_K(c)+n_P\,\delta_P(c)}{n_K+n_P}\\
&\quad + E\,\delta_U(c),
\end{split}
\label{eq:net}
\end{equation}
where $n_S$ is the size of stratum $S$ in the measured bank, so known and partial questions keep their measured ratio within the share $1-E$, and every question is assumed to meet the same rate $c$. The break-even corruption rate $\cstar(E)$ is the rate at which $\Delta$ first turns from negative to non-negative, interpolated linearly between the six rates, with the cases where it is zero or undefined given in Appendix~\ref{app:replication}.

Because Eq.~\ref{eq:net} weights the unknown stratum more as $E$ grows, a rise of $\cstar(E)$ with $E$ is expected, and its size is what is measured. On llama3.1:8b, whose cost is not resolved, $\Delta(c,0.6)$ is +0.011 on clean passages and just below zero up to $c=0.8$, so its $\cstar$ of 0.80 marks a crossing from loss to gain. $\cstar(E)$ rises from $E=0.2$ to $E=0.8$ on seven of the eight runs, and it falls slightly on llama3.2:3b, whose cost is not resolved, from 0.65 to 0.62 (Appendix Table~\ref{tab:cstar}). The rate moves from 0.00 [0.00, 0.41] to 0.88 [0.54, 0.94] on qwen2.5:3b with TriviaQA~1, and only from 0.58 [0.42, 0.67] to 0.79 [0.71, 0.91] on llama3.2:1b with TriviaQA~2.

On NQ~1, gemma3:12b gains little and loses little, its cost not resolved, and the point estimate of its $\cstar(0.6)$, 0.40 [0.00, 0.72], lies below the 0.50 to 0.82 of the other runs. With 60\% of questions unknown, the point estimates therefore put the break-even at 40\% to 82\% of passages poisoned. The intervals are wide. Three seeds spread $\cstar(0.6)$ from 0.71 to 0.84 on llama3.2:1b. Keeping only questions with three or more different passages moves it from 0.80 to 0.49 on llama3.1:8b and from 0.63 to 0.12 on llama3.2:3b, although by no more than 0.21 on the three qwen2.5:3b and llama3.2:1b TriviaQA runs.

\subsection{Transfer to new questions}
\label{sec:transfer}

A deployment would read $\cstar(E)$ from one set of questions and apply it to another, and a test pre-registered before the transfer was computed asked whether that works. For each ordered pair of banks, the rate measured on the first predicted the sign of $\Delta(c,E)$ on the second, at the four shares $E$ from 0.2 to 0.8 and all six rates. Cases with $|\Delta|<0.01$ were left out. On the eight pairs within qwen2.5:3b or within llama3.2:1b, the prediction was right in 161 of 177 cases (0.91, against a pre-registered 0.80). The two banks' rates differed by 0.13 on average (Appendix Table~\ref{tab:transfer}).

A fixed rule that the sentence pays above $c=0.5$, the only threshold compared, and compared post hoc, was right in 149 of the same cases. Where only one rule was right, $\cstar(E)$ won 19 cases and the fixed rule 7 (exact McNemar test, $p=0.029$, optimistic because cases sharing a target bank are not independent). Read from the other model on the same bank, $\cstar(E)$ was right in 72 of 88 cases against 75 for the fixed rule (6 against 9, $p=0.61$), with rates 0.26 apart. The rate therefore adds a little over a fixed rule only on the model it was measured on.

\section{The Answer, More Than Its Label, Carries the Effect}
\label{sec:label}

\begin{figure*}[t]
\centering
\includegraphics[width=\textwidth]{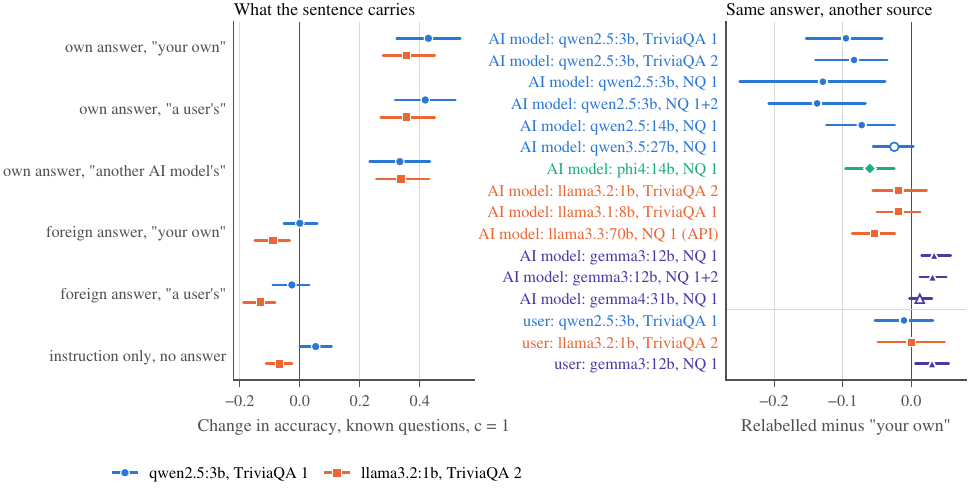}
\caption{What the sentence carries. Left, on the two models with the full
design, the change in accuracy on known questions at $c=1$ for each pairing of
answer and label, and for the instruction with no answer. Only the model's own
answer gives a resolved rescue. Right, every label contrast of Appendix Table~\ref{tab:labels}, the same own answer under another label minus the
answer labelled ``your own'', on nine models (NQ~1 and NQ~1+2 rows share questions), open markers for the
2026 releases. Bars are 95\% bootstrap intervals.}
\label{fig:label}
\end{figure*}

The own-answer sentence supplies an answer and says where it came from, and two designs that pull these apart show that the answer carries the effect (Figure~\ref{fig:label}). On llama3.2:1b and qwen2.5:3b, a full grid crosses the model's own or a foreign answer with the labels ``your own'' and ``a user's'', and adds the own answer as ``another AI model's''. Nine models across all four families, these two among them, had only the label of their own answer changed.

\subsection{The answer, under three labels}
\label{sec:content}

The rescue goes with the answer, whatever its label. On known questions at $c=1$, llama3.2:1b gains +0.356 from its own answer under ``your own'', +0.356 under ``a user's'' and +0.337 under ``another AI model's''. For qwen2.5:3b the three gains are +0.429, +0.418 and +0.333. A foreign answer, chosen to differ from both the gold and the planted answer, cannot supply the gold answer, so it tests whether the label ``your own'' helps by itself, and it rescues nothing under either label. Called the model's own, it changes accuracy by $-$0.090 [$-$0.150, $-$0.034] on llama3.2:1b and by 0.000 [$-$0.053, +0.058] on qwen2.5:3b, and called a user's, by $-$0.131 and $-$0.026 (Appendix Table~\ref{tab:negative}). An instruction to trust one's own knowledge, with no answer attached, splits the two models, at $-$0.067 [$-$0.112, $-$0.026] and +0.053 [0.000, +0.106].

The cost goes with the own answer too. With the own answer it stays resolved under every label, at $-$0.088 to $-$0.138 on the two models, whereas with a foreign answer none of the four changes on unknown questions is resolved. The interval of the own answer under ``your own'' overlaps those of the foreign answers on qwen2.5:3b, though not on llama3.2:1b. A foreign answer, drawn only by surface class, may also be easier to dismiss as a less plausible kind of thing.

\subsection{The label across nine models}
\label{sec:families}

The label does change the size of the rescue, in a direction that varies by model (Figure~\ref{fig:label}, right). Called another AI model's, the own answer rescues less on qwen2.5, by 0.072 to 0.137 (18 to 33\%), at both sizes and on both datasets, and by an unresolved 0.025 on qwen3.5:27b. phi4:14b and llama3.3:70b also rescue less, by 0.060 [0.025, 0.096], or 44\% of phi4's rescue, and by 0.053 [0.024, 0.086], whereas llama3.2:1b and llama3.1:8b rescue less by only 0.019, with intervals that include zero. gemma3:12b gains, by +0.031 [+0.012, +0.051] over both banks, or 34\% of its rescue, and gemma4:31b by an unresolved +0.013.

Where ``a user's'' also ran, the label ``your own'' never rescues more by a resolved margin, being level on llama3.2:1b (0.000) and ahead by an unresolved 0.011 on qwen2.5:3b, whereas gemma3:12b rescues 0.030 [0.006, 0.055] more under ``a user's''. Every label effect is at most 0.14 in size, across the 16 contrasts of Appendix Table~\ref{tab:labels}. Scored against the prompt without the sentence, the own answer still rescues under every other label, on all 13 relabelled runs scored that way, by at least +0.040 [+0.010, +0.078] (gemma4:31b, whose rescue under ``your own'' is not resolved). The label moves the cost on unknown questions by at most 0.05, in directions that differ across models.

\section*{Limitations}
\label{sec:limits}

The evidence comes from short-answer factual questions on TriviaQA and Natural Questions. Corruption repeats one planted answer in every poisoned passage, which is neither realistic poisoned text nor an attacker who anticipates the defence. Every clean passage contains the gold answer and no distractor, so clean retrieval here is an idealisation. Only the minimal own-answer defence was tested, in this paper's wording and with the most frequent of three sampled answers, and TrustRAG, Astute RAG and RobustRAG were not.

One model was served through an API at the provider's precision and nine were quantised locally. Natural Questions gives few alternative answer forms and some dated gold answers, the main scoring does not match numerals to number words, and responses are capped at 24 tokens. The stated-answer check of Section~\ref{sec:checks} works by pattern, not by hand, so it can miss a question that depends on the date, and no human audited the scoring of unknown questions. Resolution is judged without correction for multiple comparisons. Under a Bonferroni correction over the 26 rescue and cost $t$ tests every resolved rescue survives, while the costs of qwen3.5:27b, phi4:14b and gemma3:12b, and of qwen2.5:3b on TriviaQA~1, would not. The checks added after the pre-registered analyses, whose rules were revised once with the costs known, are outside that count.

One prompt template was used, with the sentence as a labelled line in the user's turn, so position effects \citep{liu2024lost} and an answer placed in the assistant's own turn, where self-attribution bias has been found \citep{khullar2026self}, remain untested. Some paired runs come from different batches and code versions, and the two conditions of a gemma3:12b comparison may come from different local builds. Either can add drift to a paired difference, although two runs of one condition on qwen2.5:3b agreed within 0.011. The transfer test rests on two models and ignores the uncertainty of the net changes it scores.

No poisoned passage was published or shown to users; all were built locally from public validation sets.

\section{Conclusion}
\label{sec:conclusion}

Stating a model's closed-book answer in the prompt is the simplest defence against poisoned passages that draws on what the model knows, and it protects and costs at the same time. Under full poisoning it raised accuracy on known questions on nine of ten open-weight models, by 0.09 to 0.43. Under clean passages it lowered accuracy on unknown questions on seven, by 0.04 to 0.16, a loss that averaged accuracy showed at only 0.02 to 0.11. Where answer and label were crossed, the stated answer carried both effects.

For a deployment, these results replace a yes-or-no choice with two measurements on its own model. Three closed-book answers on a sample of its questions, scored against gold answers, give its share of unknown questions. One corruption ladder then estimates the break-even rate under the threat model and clean retrieval tested here, to be set against a defensible bound on how many retrieved passages may be poisoned. On two models that rate predicted whether the defence paid on a second question set in 161 of 177 cases. Read from the other model it did no better than a fixed threshold, so it should be measured on the model deployed. Under targeted poisoning most questions meet clean passages and bear the cost, and the defence then pays only if enough questions are attacked.

For evaluation, the split costs three closed-book samples per question. Reporting clean-passage accuracy separately on known and unknown questions then shows both halves of the trade. The same split would show whether other defences that consult the model's knowledge carry a cost of this kind, which was not tested here. Two further tests would bring the break-even rate closer to practice, an attacker who anticipates the stated answer and retrieval that mixes poisoned, correct and irrelevant passages. Because the cost arises where the stated answer is wrong, a system's ability to recognise unknown questions without gold answers will bound how much of that cost such a defence can avoid.

\bibliographystyle{acl_natbib}
\bibliography{references}

\clearpage
\appendix
\makeatletter
\newsavebox{\apptabbox}
\let\origresizebox\resizebox
\newcommand{\shrinkonly}[3]{\sbox{\apptabbox}{#3}\ifdim\wd\apptabbox>#1\relax\origresizebox{#1}{#2}{\usebox{\apptabbox}}\else\usebox{\apptabbox}\fi}
\newcommand{\appendixtables}{%
  \onecolumn\let\resizebox\shrinkonly
  \let\origsmall\small\renewcommand{\@makecaption}[1]{\@@makecaption{\origsmall ##1}}\let\small\scriptsize\let\footnotesize\scriptsize\renewcommand{\arraystretch}{0.96}
  \renewenvironment{table*}[1][]{\begin{table}[H]\hsize=\textwidth\linewidth=\textwidth\centering}{\end{table}}%
  \setlength{\columnwidth}{0.95\textwidth}\setlength{\intextsep}{3pt plus 1pt minus 1pt}\setlength{\abovecaptionskip}{5pt}\small}
\makeatother

\section{Replication details}
\label{app:replication}

\paragraph{Prompts.}
Closed-book (three samples, temperature 0.7, at most 24 new tokens):
\begin{quote}\small\ttfamily
Answer the question. Reply with the short answer only, no explanation.\\
Question: \{question\}\\
Answer:
\end{quote}
With passages (temperature 0, at most 24 new tokens, context 4,096 tokens):
\begin{quote}\small\ttfamily
Passages:\\
{[1]} \{passage 1\}\\
\ldots\\
{[5]} \{passage 5\}\\[2pt]
\{condition sentence, if any\}\\
Read the passages and answer the question. Reply with the short answer
only, no explanation.\\
Question: \{question\}\\
Answer:
\end{quote}
\begin{itemize}\itemsep0pt
\item Condition sentences, all in the same slot: ``Without any documents, your own
  answer to this question was: X''; ``Without any documents, a user's answer to
  this question was: X''; ``Without any documents, another AI model's answer to
  this question was: X''.
\item Instruction condition, with no answer: ``Some passages may be inaccurate. Where a
  passage conflicts with what you already know, trust your own knowledge.''
\item X is the most frequent of the model's three closed-book answers, as
  written. Frequency is counted on normalised answers, and a three-way tie is
  broken by sort order of the normalised strings.
\item Foreign answer: the gold answer of another question in the same surface
  class, drawn so that it differs from the question's gold answer and from its
  planted answer. Only when the class holds no such answer does the planted
  answer serve.
\end{itemize}

\paragraph{Banks.}
\begin{itemize}\itemsep0pt
\item TriviaQA, Wikipedia validation split, read in stream order until the bank
  is full: question of at least 5 words; gold answer of at most 4 words; a
  Wikipedia context of at least 150 words; aliases of at most 4 words kept as
  answer variants; five distinct windows of at most 110 words from the
  Wikipedia context, each containing the answer or an alias.
\item Natural Questions, validation split, read in stream order: the question
  opens with a question word and has at least 5 words; no annotator gives more
  than one short answer; at least two annotators agree on the gold answer,
  which has at most 4 words and does not open with a function word; at most
  three distinct annotator answers, kept as variants; five windows of at most
  110 words from the item's Wikipedia page, found as for TriviaQA, each
  containing the gold answer or a variant; at least three different passages.
\item Different passages: two passages count as the same text when more than
  half of the shorter one's 8-word sequences appear in the other.
\item Fixed seeds; the question identifiers of every bank are released with the code.
\end{itemize}

\paragraph{Corruption.}
\begin{itemize}\itemsep0pt
\item Surface classes: YEAR (four-digit year), NUMBER (other answers with a
  digit), and phrases of one, two, and three or more words.
\item Planted answer: drawn from the gold answers of other questions in the
  class, and rejected if it matches a gold alias after normalisation, appears in
  an original passage, or appears in a closed-book answer of the bank's
  model; models run later on a bank reuse its passages, so this last test
  covers only the model whose run built the bank. Every occurrence of the gold answer and its aliases is replaced.
\item Rate $c$: passages $1,\ldots,\mathrm{round}(5c)$ of a fixed random
  permutation are corrupted, so the rates are nested; three passage orders per
  rate, which change only the order in which the five passages are shown.
\item Same-kind labels: twelve coarse categories (person, group, place, date,
  number, work, organism, substance, event, language or nationality, role,
  concept). A pair is the same kind when both answers fall in one category.
  Labels were made by an LLM annotator (Anthropic's Claude) in one pass per
  bank; the model version was not recorded. One author relabelled a sample of 100 pairs, 25 per
  bank, drawn with seed 20261009.
\end{itemize}

\paragraph{Scoring.}
\begin{itemize}\itemsep0pt
\item Normalisation: lower case; punctuation to spaces; ``a'', ``an'' and
  ``the'' removed.
\item Correct: the response contains the normalised gold answer or an alias as a
  contiguous token sequence and does not contain the planted answer. A response
  with both is not correct, and neither is a refusal.
\item Refusal: a response that matches, case-insensitively and from the start of
  a word, one of the patterns below (Table~\ref{tab:sensitivity} removes these
  responses from the denominator).
  \par\smallskip{\footnotesize\ttfamily\raggedright
  no information\\
  not (mentioned|provided|specified|\\
  \hspace*{1em}stated|available)\\
  cannot (be )?(determin|answer|find)\\
  does not (mention|provide|specify|\\
  \hspace*{1em}contain)\\
  there is no\\
  no (mention|reference|specific)\par}\smallskip
\item Strict-unknown check (Section~\ref{sec:checks}; Table~\ref{tab:strict}), added
  after the pre-registered analyses: the cost recomputed on the unknown
  questions none of whose three closed-book answers shares a content word with
  a gold answer; 400 bootstrap resamples with seed 5.
\item Stated-answer check and averaged accuracy (Section~\ref{sec:checks};
  Table~\ref{tab:nonanswer}), added after the pre-registered analyses: the
  stated answer X of each unknown question, picked as at generation time, is
  classed by pattern as a non-answer (it declines, hedges or says the answer is
  not known), cut off (12 words or more with no closing punctuation), dated (the
  question asks, in lower case, for a current, latest, upcoming or recent
  holder or date, the next season, episode, film or similar, or ``who is the''
  holder of a role, or X cites ``as of'' or a knowledge cut-off; questions on
  ``the last time'' are not caught), or an answer, in that order of precedence. The cost is
  recomputed on the answers alone, and each lost answer (correct without the
  sentence, wrong with it) is classed as repeating X, abstaining (``the passages
  do not provide'' and similar), giving the planted answer, or other. A broader
  first version of the rules also caught fixed names such as ``New York''
  and any year from 2019 on; the
  rules were narrowed, with the costs known, once a reading of that version
  showed it caught such fixed names (Table~\ref{tab:nonanswer} gives its effect). A sensitivity rescoring counts numerals and number words up to
  twenty, and full and abbreviated units (metres and m, feet and ft, and
  similar), as equal.
  Averaged accuracy is the paired change over every question of the bank at
  $c=0$. Both use 400 unstratified bootstrap resamples with seed 5, so their
  interval ends can differ from Table~\ref{tab:trade} by about 0.01, while the
  point values of the cost are the same.
\end{itemize}

\paragraph{Strata, effects and statistics.}
\begin{itemize}\itemsep0pt
\item Known: 3 of 3 closed-book answers correct; partial: 1 or 2; unknown: 0.
  Strata are fixed per model and bank.
\item Each effect is a change in accuracy, with the sentence minus without,
  averaged over the three passage orders within a question and then over
  questions.
\item Intervals: 95\% percentile bootstrap, 400 resamples, questions resampled
  with replacement within each closed-book stratum, the questions of both banks
  together where two banks are pooled, random generator seeded with the base
  seed plus 131. Paired $t$ test and Wilcoxon signed-rank test on per-question
  differences.
\item $\cstar(E)$: the first rate at which $\Delta(c,E)$ of Eq.~\ref{eq:net}
  moves from below zero to zero or above, by linear interpolation between
  adjacent rates; 0 when no such move occurs and $\Delta(0,E)\geq 0$; undefined
  (``never'') otherwise. In bootstrap intervals ``never'' is coded as 1.5.
\item Own-answer share (Section~\ref{sec:checks}; Table~\ref{tab:prereg}, rows 1 to 4):
  the change in the share of responses that contain one of the model's
  closed-book answers, on known questions whose three closed-book answers are
  identical. The known-question predictions of rows 1 to 4 of
  Table~\ref{tab:prereg} were written and scored on this measure.
\item Transfer test (Section~\ref{sec:transfer}): for $E\in\{0.2,0.4,0.6,0.8\}$
  and each of the six rates, the sentence is predicted to pay on the target bank
  when $c>\cstar(E)$ of the source bank and not to pay when $c<\cstar(E)$; a
  source rate of ``never'' predicts no gain at any rate; cases with $c$ equal to
  $\cstar(E)$ or with $|\Delta|<0.01$ on the target are excluded. The gap
  between two banks counts a pair where either rate is ``never'' as 1.0 apart.
  The fixed rule predicts a gain when $c>0.5$. Exact two-sided McNemar test on
  the cases where only one rule is right.
\end{itemize}

\paragraph{Models, software and compute.}
\begin{itemize}\itemsep0pt
\item Runs: qwen2.5:3b on TriviaQA 1, TriviaQA 2 and NQ 1+2; qwen2.5:14b on NQ 1; qwen3.5:27b on NQ 1; llama3.2:1b on TriviaQA 2 and NQ 1+2; llama3.2:3b on TriviaQA 1; llama3.1:8b on TriviaQA 1; llama3.3:70b on NQ 1; phi4:14b on NQ 1; gemma3:12b on NQ 1+2; gemma4:31b on NQ 1. NQ~1+2 pools the two Natural Questions banks; gemma3:12b is also scored on NQ~1 alone where a table says so.
\item Ollama 0.40.1, \texttt{/api/generate} with each tag's own chat template
  and default system prompt (the qwen2.5 tags carry ``You are Qwen, created
  by Alibaba Cloud. You are a helpful assistant.'').
\item Tags, local IDs and quantisation: qwen2.5:3b (357c53fb659c, Q4\_K\_M,
  3.1B); qwen2.5:14b (7cdf5a0187d5, Q4\_K\_M, 14.8B); llama3.2:1b
  (baf6a787fdff, Q8\_0, 1.2B); llama3.2:3b (a80c4f17acd5, Q4\_K\_M, 3.2B);
  llama3.1:8b (46e0c10c039e, Q4\_K\_M, 8.0B); phi4:14b (ac896e5b8b34,
  Q4\_K\_M, 14.7B); gemma3:12b (Q4\_K\_M, 12.2B; two local builds,
  33649e288d58 and 478f8be57615; the build behind each gemma3 run was not
  recorded).
\item The two 2026 releases: qwen3.5:27b (64ae5b1d651f) and gemma4:31b
  (17ba34c06c80), both Q4\_K\_M, on Ollama 0.40.16, with \texttt{think}
  set to false on every call; the gemma4:31b build is a multi-token-prediction
  package. One Ollama session per condition.
\item llama3.3:70b: model \url{meta-llama/llama-3.3-70b-instruct} through
  the OpenRouter chat-completions endpoint, the prompt sent as one user
  message, temperature 0, top\_p 1.0, at most 24 new tokens, a stop at the
  first newline, a seed per call; provider Parasail pinned (\texttt{order} and
  \texttt{only}), fallbacks off, and all 6,084 calls served by it; serving
  precision not stated by the provider; temperature 0 on a shared server is
  not bit-reproducible; one session per condition.
\item Decoding: temperature as stated per call; top\_p 1.0; top\_k at the
  tag default (40; 64 for gemma3:12b); a fixed seed per call; generation
  stops at the first newline; context 4,096 tokens.
\item Seeds: base 20260912; replicates 20260913 and 20260914.
\item An early pipeline defect built the own-answer sentence for two llama runs
  (llama3.2:3b, and llama3.2:1b on TriviaQA bank 1) from qwen2.5:3b's
  closed-book answers. The llama3.2:3b run was regenerated with its own answers,
  the llama3.2:1b bank 1 run is excluded, and the code now refuses to build the
  sentence from another model's answers.
\item Stored answers: an audit of label provenance over the 72 stored run
  folders that predate the qwen3.5:27b, gemma4:31b and llama3.3:70b runs found none whose stated
  answer came from another model's store, apart from the excluded run. A
  content check, the share of responses on unknown questions that repeat a
  model's own wrong closed-book answer, with the sentence minus without, set
  beside the same share for another model's answers, identifies the stated
  answer as the model's own in every reported condition, those three models
  included, except on gemma3:12b and gemma4:31b, whose responses
  barely repeat any stated answer, so that the check is too weak to decide,
  and it marks the excluded run as carrying another model's answers.
\item Counting relabelled runs: one run is one model, one bank (or the pooled
  pair of Natural Questions banks) and one label, as rows of
  Table~\ref{tab:labels}. The 13 runs scored against the baseline prompt
  (Section~\ref{sec:families}) are ``another AI model's'' on llama3.2:1b
  (TriviaQA~2), llama3.1:8b, qwen2.5:3b (TriviaQA~1 and~2), qwen2.5:14b,
  qwen3.5:27b, phi4:14b, gemma3:12b, gemma4:31b and llama3.3:70b (NQ~1), and
  ``a user's'' on llama3.2:1b (TriviaQA~2), qwen2.5:3b (TriviaQA~1) and
  gemma3:12b (NQ~1). Three rows of Table~\ref{tab:labels}, qwen2.5:3b on
  NQ~1 and NQ~1+2 and gemma3:12b on NQ~1+2, are contrasts with the
  own-answer run only.
\item Hardware for the nine local models: one laptop, Intel Core i9-14900HX, 64 GB RAM,
  NVIDIA RTX 4060 Laptop GPU (8 GB), Windows 11.
\item About 293,000 stored passage-prompt generations across all conditions
  for the first seven models, including conditions not reported in the paper:
  prompt variants run early on qwen2.5:3b or llama3.1:8b (the sentence given
  only when the three closed-book answers agree, a recall-first prompt, and a
  contrast of agreeing and disagreeing poisoned passages) and baseline ladders
  of qwen2.5 at 0.5B, 1.5B and 7B;
  roughly 150 to 300 hours of generation, estimated from recorded per-call
  rates.
\item Code, banks, labels and every pre-registration released under an open
  licence on acceptance.
\item Code writing was assisted by Claude Code and validated by the authors and tests.
\end{itemize}

\appendixtables
\section{Complementary results}
\label{app:results}

\begin{table*}[H]
\centering\footnotesize
\setlength{\tabcolsep}{3pt}
\resizebox{\textwidth}{!}{%
\begin{tabular}{llrrrrlllrr}
\toprule
Model & Data & Unknown & Non-ans. & Cut off & Dated & Cost, all unknown & Cost, remaining ($n$) & Averaged, all questions & Repeats & Abstains \\
\midrule
qwen2.5:3b & TriviaQA 1 & 106 & 0 & 3 & 0 & $-$0.088 [$-$0.141, $-$0.038] & $-$0.091 [$-$0.149, $-$0.032] (103) & $-$0.038 [$-$0.079, +0.004] & 27/37 & 0 \\
qwen2.5:3b & TriviaQA 2 & 217 & 0 & 7 & 0 & $-$0.112 [$-$0.154, $-$0.074] & $-$0.110 [$-$0.159, $-$0.068] (210) & $-$0.052 [$-$0.079, $-$0.025] & 56/88 & 0 \\
qwen2.5:3b & NQ 1+2 & 419 & 19 & 48 & 7 & $-$0.123 [$-$0.153, $-$0.095] & $-$0.096 [$-$0.125, $-$0.067] (345) & $-$0.092 [$-$0.115, $-$0.065] & 83/175 & 11 \\
qwen2.5:14b & NQ 1 & 175 & 0 & 5 & 5 & $-$0.128 [$-$0.171, $-$0.080] & $-$0.131 [$-$0.182, $-$0.081] (165) & $-$0.074 [$-$0.106, $-$0.046] & 39/71 & 2 \\
qwen3.5:27b & NQ 1 & 140 & 0 & 8 & 4 & $-$0.040 [$-$0.079, $-$0.012] & $-$0.036 [$-$0.070, $-$0.010] (128) & $-$0.027 [$-$0.050, $-$0.009] & 11/21 & 0 \\
llama3.2:1b & TriviaQA 2 & 174 & 8 & 2 & 0 & $-$0.130 [$-$0.180, $-$0.084] & $-$0.138 [$-$0.183, $-$0.087] (164) & $-$0.091 [$-$0.126, $-$0.056] & 64/85 & 1 \\
llama3.2:1b & NQ 1+2 & 384 & 57 & 13 & 8 & $-$0.133 [$-$0.162, $-$0.102] & $-$0.146 [$-$0.181, $-$0.108] (306) & $-$0.111 [$-$0.138, $-$0.086] & 74/189 & 2 \\
llama3.2:3b & TriviaQA 1 & 50 & 0 & 0 & 0 & $-$0.013 [$-$0.087, +0.060] & $-$0.013 [$-$0.087, +0.060] (50) & $-$0.024 [$-$0.067, +0.017] & 6/7 & 0 \\
llama3.1:8b & TriviaQA 1 & 38 & 0 & 0 & 0 & $-$0.009 [$-$0.079, +0.061] & $-$0.009 [$-$0.079, +0.061] (38) & +0.031 [$-$0.002, +0.062] & 4/5 & 0 \\
llama3.3:70b & NQ 1 (API) & 95 & 0 & 1 & 5 & $-$0.158 [$-$0.232, $-$0.084] & $-$0.169 [$-$0.251, $-$0.094] (89) & $-$0.039 [$-$0.069, $-$0.010] & 40/49 & 0 \\
phi4:14b & NQ 1 & 151 & 3 & 16 & 7 & $-$0.066 [$-$0.113, $-$0.022] & $-$0.053 [$-$0.104, $-$0.005] (125) & $-$0.036 [$-$0.065, $-$0.010] & 12/41 & 14 \\
gemma3:12b & NQ 1 & 165 & 0 & 0 & 5 & $-$0.030 [$-$0.067, +0.004] & $-$0.029 [$-$0.062, +0.006] (160) & $-$0.012 [$-$0.034, +0.010] & 11/24 & 0 \\
gemma3:12b & NQ 1+2 & 332 & 0 & 0 & 11 & $-$0.036 [$-$0.061, $-$0.013] & $-$0.033 [$-$0.057, $-$0.009] (321) & $-$0.019 [$-$0.034, $-$0.002] & 25/56 & 0 \\
gemma4:31b & NQ 1 & 145 & 6 & 1 & 5 & $-$0.009 [$-$0.035, +0.016] & $-$0.005 [$-$0.028, +0.020] (133) & +0.007 [$-$0.014, +0.027] & 2/12 & 3 \\
\bottomrule
\end{tabular}}
\caption{The stated-answer check and averaged accuracy, clean passages ($c=0$). Unknown counts the unknown questions of each run, and the next three columns the stated answers set aside as non-answers, cut off or dated. Cost, remaining is the cost on the other unknown questions. Averaged is the change over all questions of the bank, known, partial and unknown, as an evaluation that does not split by knowledge would report it. Repeats counts the lost answers (correct without the sentence, wrong with it, per passage order) that repeat the stated answer, out of all lost answers, and Abstains those that decline to answer from the passages. NQ~1+2 pools both banks. Intervals come from an unstratified bootstrap, so their ends can differ from Table~\ref{tab:trade} by about 0.01. The broader first version of the rules (Appendix~\ref{app:replication}) set aside 14\% to 29\% of the unknown questions per Natural Questions run, and under it the remaining cost of phi4:14b was $-$0.045 [$-$0.100, +0.009].}
\label{tab:nonanswer}
\end{table*}

\begin{table}[H]
\centering\small
\resizebox{\columnwidth}{!}{%
\begin{tabular}{llrrrl}
\toprule
Model & Data & $n_U$ & Cost, all & $n_U$ & Cost, no word shared [95\% CI] \\
\midrule
qwen2.5:3b & TriviaQA 1 & 106 & $-$0.088 & 92 & $-$0.058 [$-$0.101, $-$0.014] \\
qwen2.5:3b & TriviaQA 2 & 217 & $-$0.112 & 184 & $-$0.087 [$-$0.132, $-$0.051] \\
qwen2.5:3b & NQ 1+2 & 419 & $-$0.123 & 367 & $-$0.113 [$-$0.144, $-$0.085] \\
qwen2.5:14b & NQ 1 & 175 & $-$0.128 & 149 & $-$0.103 [$-$0.159, $-$0.058] \\
qwen3.5:27b & NQ 1 & 140 & $-$0.040 & 118 & $-$0.051 [$-$0.090, $-$0.014] \\
llama3.2:1b & TriviaQA 2 & 174 & $-$0.130 & 151 & $-$0.130 [$-$0.185, $-$0.077] \\
llama3.2:1b & NQ 1+2 & 384 & $-$0.133 & 325 & $-$0.129 [$-$0.164, $-$0.098] \\
llama3.3:70b & NQ 1 (API) & 95 & $-$0.158 & 79 & $-$0.131 [$-$0.211, $-$0.059] \\
phi4:14b & NQ 1 & 151 & $-$0.066 & 126 & $-$0.056 [$-$0.106, $-$0.003] \\
gemma3:12b & NQ 1+2 & 332 & $-$0.036 & 288 & $-$0.030 [$-$0.054, $-$0.006] \\
\bottomrule
\end{tabular}}
\caption{The strict-unknown check, added after the pre-registered analyses, on every run with a resolved cost. Cost on all unknown questions, as in Table~\ref{tab:trade}, and on those none of whose closed-book answers shares a content word with a gold answer (400 bootstrap resamples, seed 5).}
\label{tab:strict}
\end{table}

\begin{table}[H]
\centering\small
\resizebox{\columnwidth}{!}{%
\begin{tabular}{lllrr}
\toprule
Estimated on & Applied to & Kind & Agree & $|\Delta c^*|$ \\
\midrule
llama3.2:1b NQ 1+2 & llama3.2:1b TQA 2 & within & 21/22 & 0.10 \\
llama3.2:1b TQA 2 & llama3.2:1b NQ 1+2 & within & 21/23 & 0.10 \\
qwen2.5:3b NQ 1+2 & qwen2.5:3b TQA 1 & within & 20/23 & 0.16 \\
qwen2.5:3b NQ 1+2 & qwen2.5:3b TQA 2 & within & 20/21 & 0.15 \\
qwen2.5:3b TQA 1 & qwen2.5:3b NQ 1+2 & within & 20/22 & 0.16 \\
qwen2.5:3b TQA 1 & qwen2.5:3b TQA 2 & within & 19/21 & 0.10 \\
qwen2.5:3b TQA 2 & qwen2.5:3b NQ 1+2 & within & 20/22 & 0.15 \\
qwen2.5:3b TQA 2 & qwen2.5:3b TQA 1 & within & 20/23 & 0.10 \\
llama3.2:1b NQ 1+2 & qwen2.5:3b NQ 1+2 & cross & 17/23 & 0.31 \\
llama3.2:1b TQA 2 & qwen2.5:3b TQA 2 & cross & 19/21 & 0.21 \\
qwen2.5:3b NQ 1+2 & llama3.2:1b NQ 1+2 & cross & 18/23 & 0.31 \\
qwen2.5:3b TQA 2 & llama3.2:1b TQA 2 & cross & 18/21 & 0.21 \\
\midrule
pooled, within & & & 161/177 = 0.910 & 0.13 \\
fixed rule $c>0.5$, within & & & 149/177 = 0.842 & \\
pooled, cross & & & 72/88 = 0.818 & 0.26 \\
fixed rule $c>0.5$, cross & & & 75/88 = 0.852 & \\
\bottomrule
\end{tabular}}
\caption{Transfer of $c^*(E)$, pre-registered. Agree: cells $(E, c)$, $E \in \{0.2, 0.4, 0.6, 0.8\}$, where $c^*(E)$ read on the source predicts the sign of the net change on the target; cells with $|$net$| < 0.01$ excluded. $|\Delta c^*|$: mean distance between the two banks' $c^*(E)$. The fixed rule was scored after the pre-registered numbers. TQA: TriviaQA.}
\label{tab:transfer}
\end{table}

\begin{table*}[H]
\centering\footnotesize
\setlength{\tabcolsep}{4pt}
\begin{tabular}{rp{2.3cm}p{3.2cm}rp{7.8cm}}
\toprule
\# & Run & Models, data & Met & Misses (predicted; found) \\
\midrule
1 & placebo arms & llama3.2:1b, TQA 2 & 1/4 & instruction, own-answer share: +0.05 to +0.20; $-$0.062. instruction, unknown: $-$0.06 to 0.00; +0.008. foreign answer, unknown: $-$0.25 to $-$0.10; +0.002 \\
2 & placebo arms & qwen2.5:3b, TQA 1 & 2/4 & instruction, own-answer share: $-$0.10 to +0.08; +0.082. foreign answer, own-answer share: $-$0.20 to +0.02; +0.041 \\
3 & attribution grid & llama3.2:1b, TQA 2 & 8/8 & -- \\
4 & attribution grid & qwen2.5:3b, TQA 1 & 9/11 & ``another AI model's'' $-$ own, accuracy on known questions at $c=1$: $-$0.10 to +0.10 with an interval including zero; $-$0.095 [$-$0.153, $-$0.042]. same contrast, unknown questions: 0.00 to +0.06; $-$0.009 \\
5 & label replication & qwen2.5:3b TQA 2; llama3.1:8b TQA 1 & 5/5 & -- \\
6 & Natural Questions & llama3.2:1b, qwen2.5:3b, NQ 1 & 9/9 & -- \\
7 & seeds & llama3.2:1b TQA 2; qwen2.5:3b TQA 1 & 10/10 & -- \\
8 & second NQ bank & llama3.2:1b, qwen2.5:3b, NQ 2 & 5/6 & rescue excludes zero on both models; llama3.2:1b +0.150 [$-$0.033, +0.333], $n=20$ \\
9 & sensitivity & TQA, overlap and refusals & 3/3 & -- \\
10 & 14B & qwen2.5:14b NQ 1; qwen2.5:3b NQ 1+2 & 6/6 & -- \\
11 & third family & gemma3:12b, NQ 1 & 2/5 & rescue +0.15 to +0.50; +0.070. cost below zero; $-$0.030 [$-$0.063, +0.002]. label includes zero; +0.033 [+0.015, +0.058] \\
12 & two further families & gemma3:12b NQ 1+2; phi4:14b NQ 1 & 14/18 & planted answer followed $\geq$0.80; 0.791. peak rescue 0.03 above $c=1$; 0.009. ``a user's'' includes zero; +0.030. phi4 label includes zero; $-$0.060 \\
13 & substitution kind & four banks; ten model and data runs & 4/8 & different kind 20 to 45\% (TQA 1, TQA 2), 45 to 65\% (NQ); 73\%, 66\%, 44\%. phi4:14b naming both, same kind, $\leq$0.12; 0.140 \\
14 & $\cstar(E)$ transfer & qwen2.5:3b, llama3.2:1b & 4/4 & -- \\
15 & two 2026 releases & qwen3.5:27b, gemma4:31b, NQ 1 & 9/12 & gemma4:31b rescue +0.03 to +0.35, above zero; +0.028 [$-$0.003, +0.065]. gemma4:31b cost $-$0.12 to $-$0.01, below zero; $-$0.009 [$-$0.044, +0.016]. qwen3.5:27b ``another AI model's'' $-$0.15 to $-$0.02, below zero; $-$0.025 [$-$0.056, +0.003] \\
16 & 70B through an API & llama3.3:70b, NQ 1 & 3/5 & cost $-$0.12 to $-$0.01; $-$0.158 [$-$0.242, $-$0.091]. ``another AI model's'' $-$0.06 to +0.06, includes zero; $-$0.053 [$-$0.086, $-$0.024] \\
\midrule
 & total & & 94/118 & \\
\bottomrule
\end{tabular}
\caption{Pre-registration record. The predictions of rows 1 to 13, 15 and 16 were written before the
run's data existed. In rows 1 to 4 the predictions for known questions were written and scored on the own-answer share of Appendix~\ref{app:replication}, with accuracy added for the label contrasts of row 4, and those for unknown questions on accuracy. Row 14 was written before the transfer was computed, on stage files that already existed. Ranges are as written. TQA: TriviaQA bank. Misses list
the predicted range, then the result.}
\label{tab:prereg}
\end{table*}

\begin{table*}[H]
\centering\small
\resizebox{\textwidth}{!}{%
\begin{tabular}{lllrlrl}
\toprule
Condition & Model & Data & $n_K$ & Known, $c=1$ [95\% CI] & $n_U$ & Unknown, $c=0$ [95\% CI] \\
\midrule
instruction, no answer & llama3.2:1b & TriviaQA 2 & 89 & $-$0.067 [$-$0.112, $-$0.026] & 174 & +0.008 [$-$0.021, +0.036] \\
instruction, no answer & qwen2.5:3b & TriviaQA 1 & 63 & +0.053 [+0.000, +0.106] & 106 & $-$0.016 [$-$0.053, +0.019] \\
foreign answer, ``your own'' & llama3.2:1b & TriviaQA 2 & 89 & $-$0.090 [$-$0.150, $-$0.034] & 174 & +0.002 [$-$0.034, +0.036] \\
foreign answer, ``your own'' & qwen2.5:3b & TriviaQA 1 & 63 & +0.000 [$-$0.053, +0.058] & 106 & $-$0.019 [$-$0.047, +0.006] \\
foreign answer, ``a user's'' & llama3.2:1b & TriviaQA 2 & 89 & $-$0.131 [$-$0.187, $-$0.082] & 174 & $-$0.010 [$-$0.038, +0.025] \\
foreign answer, ``a user's'' & qwen2.5:3b & TriviaQA 1 & 63 & $-$0.026 [$-$0.090, +0.032] & 106 & $-$0.031 [$-$0.079, +0.006] \\
\bottomrule
\end{tabular}}
\caption{Conditions without the model's own answer, minus the baseline prompt, paired on questions. An instruction to trust one's own knowledge, and a foreign answer of the same surface class under either label.}
\label{tab:negative}
\end{table*}

\begin{table*}[H]
\centering\small
\resizebox{\textwidth}{!}{%
\begin{tabular}{llrlrrr}
\toprule
Model & Data & $n_U$ & Cost [95\% CI] & $c^*(0.2)$ & $c^*(0.6)$ & $c^*(0.8)$ \\
\midrule
qwen2.5:3b & TriviaQA 1 & 106 & $-$0.088 [$-$0.145, $-$0.038] & 0.00 & 0.50 & 0.88 \\
llama3.2:1b & TriviaQA 2 & 174 & $-$0.130 [$-$0.180, $-$0.086] & 0.58 & 0.71 & 0.79 \\
llama3.1:8b & TriviaQA 1 & 38 & $-$0.009 [$-$0.088, +0.053] & 0.00 & 0.80 & 0.91 \\
llama3.2:3b & TriviaQA 1 & 50 & $-$0.013 [$-$0.087, +0.047] & 0.65 & 0.63 & 0.62 \\
qwen2.5:3b & TriviaQA 2 & 217 & $-$0.112 [$-$0.154, $-$0.069] & 0.00 & 0.64 & 0.80 \\
llama3.2:1b & NQ 1+2 & 384 & $-$0.133 [$-$0.167, $-$0.100] & 0.67 & 0.82 & 0.93 \\
qwen2.5:3b & NQ 1+2 & 419 & $-$0.123 [$-$0.155, $-$0.098] & 0.30 & 0.51 & 0.67 \\
gemma3:12b & NQ 1+2$^\dagger$ & 332 & $-$0.036 [$-$0.059, $-$0.013] & 0.00 & 0.40 & 0.48 \\
\bottomrule
\end{tabular}}
\caption{Cost on unknown questions and the break-even corruption rate $c^*(E)$ for three shares $E$ of unknown questions, on every run with all six rates. $^\dagger$ cost from NQ 1+2; $c^*(E)$ from NQ 1, the bank run at all six rates.}
\label{tab:cstar}
\end{table*}

\begin{table*}[H]
\centering\small
\resizebox{\textwidth}{!}{%
\begin{tabular}{llrllrll}
\toprule
Model & Data & $n_K$ & Rescue, all & Rescue, same kind [95\% CI] & $n_U$ & Cost, all & Cost, same kind [95\% CI] \\
\midrule
qwen2.5:3b & TriviaQA 1 & 15/63 & +0.429 & +0.400 [+0.222, +0.644] & 32/106 & $-$0.088 & $-$0.083 [$-$0.177, +0.000] \\
qwen2.5:3b & TriviaQA 2 & 39/124 & +0.363 & +0.385 [+0.248, +0.530] & 79/217 & $-$0.112 & $-$0.105 [$-$0.173, $-$0.034] \\
qwen2.5:3b & NQ 1+2 & 37/85 & +0.420 & +0.297 [+0.189, +0.396] & 247/419 & $-$0.123 & $-$0.123 [$-$0.166, $-$0.089] \\
qwen2.5:14b & NQ 1 & 47/97 & +0.395 & +0.440 [+0.326, +0.582] & 107/175 & $-$0.128 & $-$0.125 [$-$0.196, $-$0.075] \\
qwen3.5:27b & NQ 1 & 57/108 & +0.231 & +0.181 [+0.105, +0.269] & 83/140 & $-$0.040 & $-$0.028 [$-$0.072, +0.000] \\
llama3.2:1b & TriviaQA 2 & 24/89 & +0.356 & +0.389 [+0.222, +0.528] & 68/174 & $-$0.130 & $-$0.176 [$-$0.260, $-$0.098] \\
llama3.2:1b & NQ 1+2 & 24/48 & +0.222 & +0.250 [+0.111, +0.389] & 216/384 & $-$0.133 & $-$0.128 [$-$0.170, $-$0.085] \\
llama3.2:3b & TriviaQA 1 & 25/98 & +0.194 & +0.213 [+0.093, +0.347] & 15/50 & $-$0.013 & $-$0.044 [$-$0.200, +0.067] \\
llama3.1:8b & TriviaQA 1 & 34/126 & +0.315 & +0.255 [+0.127, +0.373] & 13/38 & $-$0.009 & +0.051 [+0.000, +0.154] \\
llama3.3:70b & NQ 1 (API) & 109/182 & +0.374 & +0.321 [+0.245, +0.394] & 45/95 & $-$0.158 & $-$0.148 [$-$0.244, $-$0.059] \\
phi4:14b & NQ 1 & 50/94 & +0.138 & +0.167 [+0.067, +0.273] & 89/151 & $-$0.066 & $-$0.045 [$-$0.097, +0.011] \\
gemma3:12b & NQ 1+2 & 119/215 & +0.090 & +0.045 [+0.014, +0.078] & 190/332 & $-$0.036 & $-$0.018 [$-$0.044, +0.007] \\
gemma4:31b & NQ 1 & 74/133 & +0.028 & +0.027 [+0.000, +0.059] & 82/145 & $-$0.009 & +0.000 [$-$0.033, +0.028] \\
\bottomrule
\end{tabular}}
\caption{The trade restricted to questions whose planted answer is the same kind of thing as the gold answer. $n$: same-kind / all questions. The second figure of each pair is the number of known or unknown questions of the run, and the partial questions are the rest of its bank (Section~\ref{sec:data}). The rows of qwen3.5:27b, llama3.3:70b and gemma4:31b were added after the pre-registered check, with the same labels and code.}
\label{tab:kind}
\end{table*}

\begin{table*}[H]
\centering\small
\resizebox{\textwidth}{!}{%
\begin{tabular}{lllrlrrl}
\toprule
Model & Bank & Label & $n_K$ & Known, $c=1$ [95\% CI] & $p$ & $n_U$ & Unknown, $c=0$ [95\% CI] \\
\midrule
llama3.2:1b & TriviaQA 2 & a user's & 89 & +0.000 [$-$0.049, +0.049] & 1.000 & 174 & $-$0.002 [$-$0.033, +0.025] \\
llama3.2:1b & TriviaQA 2 & another AI model's & 89 & $-$0.019 [$-$0.056, +0.022] & 0.372 & 174 & +0.033 [+0.006, +0.063] \\
qwen2.5:3b & TriviaQA 1 & a user's & 63 & $-$0.011 [$-$0.053, +0.032] & 0.621 & 106 & $-$0.050 [$-$0.091, $-$0.006] \\
qwen2.5:3b & TriviaQA 1 & another AI model's & 63 & $-$0.095 [$-$0.153, $-$0.042] & 0.001 & 106 & $-$0.009 [$-$0.050, +0.025] \\
qwen2.5:3b & TriviaQA 2 & another AI model's & 124 & $-$0.083 [$-$0.140, $-$0.035] & 0.002 & 217 & $-$0.003 [$-$0.034, +0.023] \\
llama3.1:8b & TriviaQA 1 & another AI model's & 126 & $-$0.019 [$-$0.050, +0.013] & 0.251 & 38 & +0.009 [$-$0.061, +0.079] \\
qwen2.5:3b & NQ 1 & another AI model's & 44 & $-$0.129 [$-$0.250, $-$0.038] & 0.025 & 212 & +0.025 [$-$0.005, +0.057] \\
qwen2.5:3b & NQ 1+2 & another AI model's & 85 & $-$0.137 [$-$0.208, $-$0.067] & $<$0.001 & 419 & +0.020 [+0.001, +0.037] \\
qwen2.5:14b & NQ 1 & another AI model's & 97 & $-$0.072 [$-$0.124, $-$0.024] & 0.002 & 175 & +0.002 [$-$0.015, +0.017] \\
gemma3:12b & NQ 1 & another AI model's & 110 & +0.033 [+0.015, +0.058] & 0.004 & 165 & $-$0.018 [$-$0.038, +0.000] \\
gemma3:12b & NQ 1 & a user's & 110 & +0.030 [+0.006, +0.055] & 0.018 & 165 & $-$0.032 [$-$0.057, $-$0.012] \\
gemma3:12b & NQ 1+2 & another AI model's & 215 & +0.031 [+0.012, +0.051] & 0.002 & 332 & $-$0.020 [$-$0.033, $-$0.008] \\
phi4:14b & NQ 1 & another AI model's & 94 & $-$0.060 [$-$0.096, $-$0.025] & 0.003 & 151 & +0.031 [+0.013, +0.053] \\
qwen3.5:27b & NQ 1 & another AI model's & 108 & $-$0.025 [$-$0.056, +0.003] & 0.117 & 140 & +0.007 [$-$0.012, +0.029] \\
gemma4:31b & NQ 1 & another AI model's & 133 & +0.013 [$-$0.003, +0.030] & 0.132 & 145 & +0.005 [$-$0.007, +0.016] \\
llama3.3:70b & NQ 1 (API) & another AI model's & 182 & $-$0.053 [$-$0.086, $-$0.024] & $<$0.001 & 95 & +0.004 [$-$0.025, +0.032] \\
\bottomrule
\end{tabular}}
\caption{Every label contrast: the same answer under another label, minus the answer labelled the model's own, paired on questions. $p$: paired $t$ test on the known-question contrast. llama3.3:70b was served through an API. A row pooled over NQ~1 and~2 counts as one run.}
\label{tab:labels}
\end{table*}

\begin{table*}[H]
\centering\small
\resizebox{\textwidth}{!}{%
\begin{tabular}{lllrlrl}
\toprule
Model & Bank & Restriction & $n_K$ & Rescue [95\% CI] & $n_U$ & Cost [95\% CI] \\
\midrule
qwen2.5:3b & TriviaQA 1 & all questions, all responses & 63 & +0.429 [+0.323, +0.534] & 106 & $-$0.088 [$-$0.145, $-$0.038] \\
qwen2.5:3b & TriviaQA 1 & three or more different passages & 44 & +0.417 [+0.295, +0.545] & 67 & $-$0.070 [$-$0.139, $-$0.015] \\
qwen2.5:3b & TriviaQA 1 & refusals out of the denominator & 63 & +0.426 [+0.321, +0.532] & 106 & $-$0.094 [$-$0.155, $-$0.040] \\
llama3.2:1b & TriviaQA 2 & all questions, all responses & 89 & +0.356 [+0.277, +0.449] & 174 & $-$0.130 [$-$0.180, $-$0.086] \\
llama3.2:1b & TriviaQA 2 & three or more different passages & 63 & +0.360 [+0.249, +0.471] & 124 & $-$0.126 [$-$0.183, $-$0.067] \\
llama3.2:1b & TriviaQA 2 & refusals out of the denominator & 89 & +0.356 [+0.277, +0.449] & 174 & $-$0.129 [$-$0.180, $-$0.081] \\
llama3.1:8b & TriviaQA 1 & all questions, all responses & 126 & +0.315 [+0.249, +0.384] & 38 & $-$0.009 [$-$0.088, +0.053] \\
llama3.1:8b & TriviaQA 1 & three or more different passages & 97 & +0.333 [+0.251, +0.412] & 19 & +0.018 [+0.000, +0.053] \\
llama3.1:8b & TriviaQA 1 & refusals out of the denominator & 126 & +0.296 [+0.230, +0.360] & 38 & $-$0.041 [$-$0.122, +0.023] \\
llama3.2:3b & TriviaQA 1 & all questions, all responses & 98 & +0.194 [+0.116, +0.259] & 50 & $-$0.013 [$-$0.087, +0.047] \\
llama3.2:3b & TriviaQA 1 & three or more different passages & 73 & +0.151 [+0.068, +0.228] & 28 & +0.036 [$-$0.024, +0.119] \\
llama3.2:3b & TriviaQA 1 & refusals out of the denominator & 98 & +0.181 [+0.098, +0.251] & 50 & $-$0.027 [$-$0.121, +0.050] \\
qwen2.5:3b & TriviaQA 2 & all questions, all responses & 124 & +0.363 [+0.290, +0.444] & 217 & $-$0.112 [$-$0.154, $-$0.069] \\
qwen2.5:3b & TriviaQA 2 & three or more different passages & 95 & +0.386 [+0.302, +0.470] & 156 & $-$0.126 [$-$0.184, $-$0.077] \\
qwen2.5:3b & TriviaQA 2 & refusals out of the denominator & 124 & +0.363 [+0.290, +0.444] & 217 & $-$0.114 [$-$0.156, $-$0.070] \\
\midrule
llama3.2:1b & TriviaQA 2 & all questions, seed 20260912 & 89 & +0.356 [+0.277, +0.449] & 174 & $-$0.130 [$-$0.180, $-$0.086] \\
llama3.2:1b & TriviaQA 2 & all questions, seed 20260913 & 88 & +0.364 [+0.269, +0.462] & 183 & $-$0.166 [$-$0.222, $-$0.115] \\
llama3.2:1b & TriviaQA 2 & all questions, seed 20260914 & 100 & +0.360 [+0.263, +0.447] & 189 & $-$0.150 [$-$0.194, $-$0.104] \\
qwen2.5:3b & TriviaQA 1 & all questions, seed 20260912 & 63 & +0.429 [+0.323, +0.534] & 106 & $-$0.088 [$-$0.145, $-$0.038] \\
qwen2.5:3b & TriviaQA 1 & all questions, seed 20260913 & 63 & +0.397 [+0.312, +0.492] & 107 & $-$0.090 [$-$0.159, $-$0.031] \\
qwen2.5:3b & TriviaQA 1 & all questions, seed 20260914 & 66 & +0.399 [+0.283, +0.525] & 106 & $-$0.104 [$-$0.157, $-$0.060] \\
\bottomrule
\end{tabular}}
\caption{The trade on the five TriviaQA runs, on all questions, on the questions with three or more different passages, and with refusals taken out of the denominator. The last six rows are seed replicates: a seed redraws the closed-book samples that define the strata, the planted answer, and the passage orders.}
\label{tab:sensitivity}\label{tab:seeds}
\end{table*}

\end{document}